\documentclass[letterpaper, 10 pt, conference]{ieeeconf}

\IEEEoverridecommandlockouts
\usepackage{graphicx}
\usepackage{booktabs}
\usepackage{amsmath}
\usepackage{amssymb}
\usepackage{cite}
\usepackage{url}
\usepackage{float}
\usepackage[hidelinks]{hyperref}
\hypersetup{
  pdftitle={STGSD: Street Gaussians with DIFIX for High-Quality Novel View Synthesis},
  pdfauthor={Wenhao Chen, Shenxin Wu, Feipeng Zhang, Zequan Bao, Yongxin Ge}
}

\title{\LARGE \bf
STGSD: Street Gaussians with DIFIX for High-Quality Novel View Synthesis
}

\author{
Wenhao Chen, Shenxin Wu, Feipeng Zhang, Zequan Bao, Yongxin Ge$^{*}$%
\thanks{\raggedright All authors are with the School of Big Data and Software Engineering,
Chongqing University, Chongqing, China.
Emails: chenwenhao@stu.cqu.edu.cn, 30062360@alu.cqu.edu.cn,
202524131027T@stu.cqu.edu.cn, 202524131078T@stu.cqu.edu.cn,
yongxinge@cqu.edu.cn.\newline $^{*}$Corresponding author.}%
}

\begin{document}
\maketitle
\thispagestyle{empty}
\pagestyle{empty}

\begin{abstract}
Photorealistic reconstruction of dynamic urban scenes is important for
autonomous driving simulation and novel-view synthesis. Although Street
Gaussians~\cite{yan2024streetgaussians} provides an efficient compositional
representation of static backgrounds and moving vehicles, its performance is
still limited by the narrow camera trajectories and insufficient viewpoint
coverage of driving datasets. Consequently, renderings from novel viewpoints
often contain blurry textures, floating artifacts, and incomplete structures.
To address this problem, we propose Street Gaussians with DIFIX (STGSD), a
DIFIX-enhanced Street Gaussian framework for high-quality dynamic street-scene
reconstruction. During training, STGSD leverages DIFIX in two complementary
ways: enhancing renderings from observed views to improve overall image
quality, and generating high-quality pseudo novel-view targets around the
captured trajectory to improve the reconstruction fidelity of static scene
regions. The former improves the clarity of captured-view supervision, while
the latter provides high-quality auxiliary supervision for under-constrained
viewpoints. Together, these two forms of supervision enable STGSD to produce
fewer artifacts, sharper renderings, and higher-quality 3D reconstruction.
The resulting Gaussian representation directly supports novel-view rendering
without additional diffusion-based post-processing at inference time.
Experiments on the Waymo Open Dataset~\cite{sun2020scalability} and
KITTI~\cite{geiger2012we} demonstrate that STGSD improves novel-view rendering
quality and reduces reconstruction artifacts while retaining an efficient
compositional representation for autonomous-driving scene reconstruction.

\end{abstract}

\section{Introduction}
\label{sec:introduction}

Novel view synthesis (NVS) aims to render photorealistic images from
unobserved viewpoints given a set of calibrated input images. It is an
important component of autonomous driving simulation, digital twins, and
virtual data generation. Neural Radiance Fields (NeRF)~\cite{mildenhall2020nerf} achieve high-quality view synthesis through
continuous volumetric representations, but their expensive optimization and
rendering have motivated more efficient explicit alternatives. 3D Gaussian
Splatting (3DGS)~\cite{kerbl2023gaussians} represents scenes using explicit
anisotropic Gaussian primitives and enables high-quality real-time rendering.
Despite this progress, reconstructing dynamic driving scenes with consistently
high visual quality remains difficult.

\begin{figure*}[t]
    \centering
    \includegraphics[width=\textwidth]{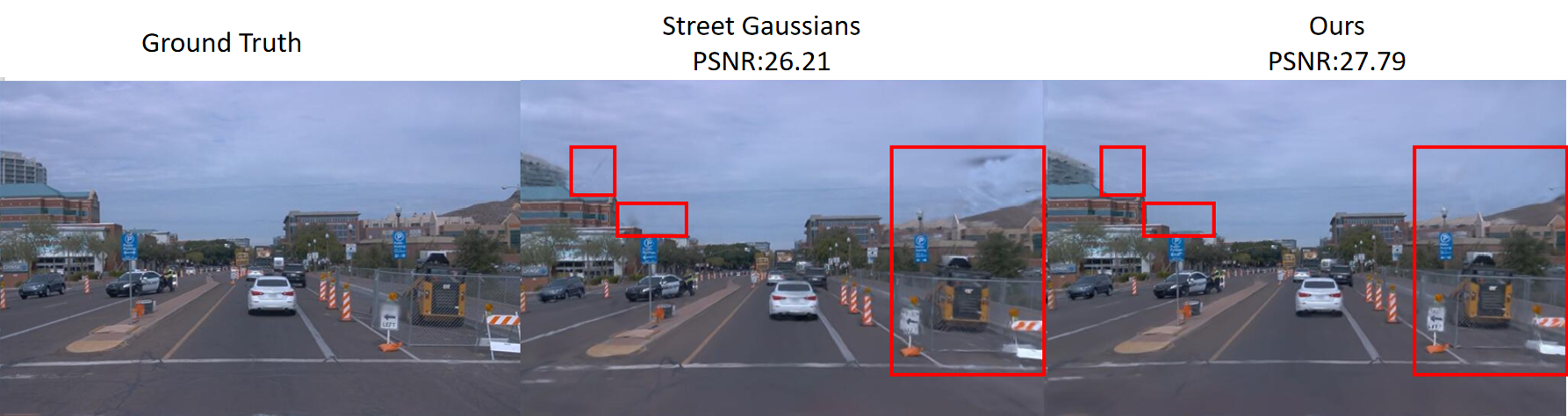}
    \caption{Rendering results on the Waymo Open Dataset. Street Gaussians
    suffers from blur and structural artifacts when rendering novel viewpoints,
    while STGSD produces sharper details and cleaner structures through
    DIFIX-guided training.}
    \label{fig:rendering_comparison}
\end{figure*}

We identify two major challenges in this setting. \textbf{First, dynamic
driving scenes themselves are difficult to reconstruct with high fidelity.}
Unlike static scenes, street environments contain independently moving objects,
frequent occlusions, changing foreground--background relationships, and
imperfect object tracking. These factors weaken multi-view photometric
consistency and make per-scene optimization susceptible to blurry appearance,
ghosting, incomplete structures, and unstable object boundaries. Existing
dynamic Gaussian methods improve static--dynamic decomposition and motion
modeling
~\cite{yan2024streetgaussians,zhou2024drivinggaussian,zhou2024hugs,
huang2026s3gaussian,peng2025desiregs,sun2025splatflow,wei2025emd},
but their reconstruction quality is still fundamentally determined by the
available image observations and photometric supervision. Persistent
rendering degradations are therefore difficult to recover once they are
encoded into the Gaussian representation.

\textbf{Second, driving data inherently provides insufficient viewpoint
coverage.} Vehicle-mounted cameras usually follow a narrow forward-moving
trajectory, leaving many scene regions sparsely observed from lateral or
off-trajectory viewpoints. Gaussian primitives in these under-constrained
regions can overfit the captured views and produce blurred textures, floating
artifacts, or incomplete geometry.
Existing sparse-view methods alleviate this problem through geometric priors,
virtual-view constraints, co-regularization, and model regularization
~\cite{li2024dngaussian,zhang2024corgs,zhu2024fsgs,
yu2024mipsplatting,xu2025dropoutgs,zheng2025nexusgs,
jang2025comapgs}. However, such constraints provide limited image-level
information about how weakly observed regions should actually appear.

Diffusion models offer a promising complement because their learned image
priors can restore degraded renderings and provide plausible appearance
information for under-observed regions
~\cite{liu2024enhancer,kong2025generative,zhong2025taming,
yu2025sgd,yan2025streetcrafter,du2025rgegs}. Among them,
DIFIX3D+ (hereafter referred to as DIFIX)
~\cite{wu2025difix3dplus} is particularly attractive because it performs
correction rather than unconstrained scene generation: given an imperfect
NeRF or 3DGS rendering, its single-step diffusion model removes artifacts
while largely preserving the existing scene content. This property makes
DIFIX suitable for providing image-level restoration guidance to an existing
3D representation.

However, directly transferring DIFIX to dynamic driving
scenes is non-trivial. DIFIX is designed as a general artifact-
restoration model for imperfect 3D renderings and does
not explicitly model scene timestamps, object motion states,
or the static--dynamic decomposition required by driving
scenes~\cite{wu2025difix3dplus}. Consequently, corrections that are reasonable for
static or geometrically stable regions may become unreliable
around moving vehicles, occlusions, and foreground--
background boundaries, potentially introducing temporally
inconsistent details~\cite{wang2026faithfusion}.
Moreover, applying DIFIX only as a
post-rendering enhancer improves individual output images
but does not fully transfer its restoration prior into the
underlying dynamic 3D representation. These limitations
motivate a driving-oriented integration of DIFIX rather than
its direct application.

To this end, we propose \textbf{STGSD}, a training-stage DIFIX-guided
framework built upon Street Gaussians. Our design directly targets the two
challenges above through two complementary components. For the first
challenge, \textbf{observed-view enhancement} applies DIFIX to renderings at
captured camera poses and uses the corrected observations as image-level
restoration guidance. This introduces an artifact-aware prior into the
optimization and improves the quality of the reconstructed scene rather than
merely enhancing the final rendered image. For the second challenge,
\textbf{pseudo novel-view generation} samples additional viewpoints around
the captured trajectory and uses DIFIX to construct high-quality pseudo
observations, thereby supplying appearance supervision where real
observations are unavailable. To adapt this process to dynamic driving
scenes, unreliable moving-object and foreground--background boundary regions
are excluded from pseudo novel-view supervision through boundary-aware
masking. Thus, the generative prior is concentrated on static and
geometrically reliable regions instead of being indiscriminately applied to
the entire dynamic scene.

By combining higher-quality supervision at observed viewpoints with expanded
supervision at previously unobserved viewpoints, STGSD improves both the
fidelity and viewpoint robustness of the underlying Street Gaussian
representation. As shown in Fig.~\ref{fig:rendering_comparison}, this joint
improvement leads to cleaner scene structures, sharper details, and fewer
rendering artifacts compared with the original Street Gaussians. Importantly,
DIFIX is used only during training: after optimization, the Gaussian
representation directly renders novel views without diffusion-based
post-processing. Experiments on the Waymo Open
Dataset~\cite{sun2020scalability} and KITTI~\cite{geiger2012we} further demonstrate the effectiveness of STGSD.

Our main contributions are summarized as follows:
\begin{itemize}
    \item We propose STGSD, a training-stage framework that integrates the
    image restoration prior of DIFIX into Street Gaussians to improve
    high-quality novel-view synthesis for dynamic driving scenes, while
    requiring no diffusion-based post-processing at inference time.

    \item We introduce an \textbf{observed-view enhancement} strategy that
    injects DIFIX-based artifact correction into captured-view optimization,
    providing complementary image-level guidance for reducing blur and
    reconstruction artifacts in the underlying Gaussian representation.

    \item We introduce a \textbf{pseudo novel-view generation} strategy that
    expands supervision beyond the narrow driving trajectory to improve
    under-constrained regions. Boundary-aware masking is incorporated into
    this process to suppress unreliable diffusion supervision in dynamic
    regions and preserve scene consistency.
\end{itemize}

\begin{figure*}[t]
    \centering
    \includegraphics[width=\textwidth]{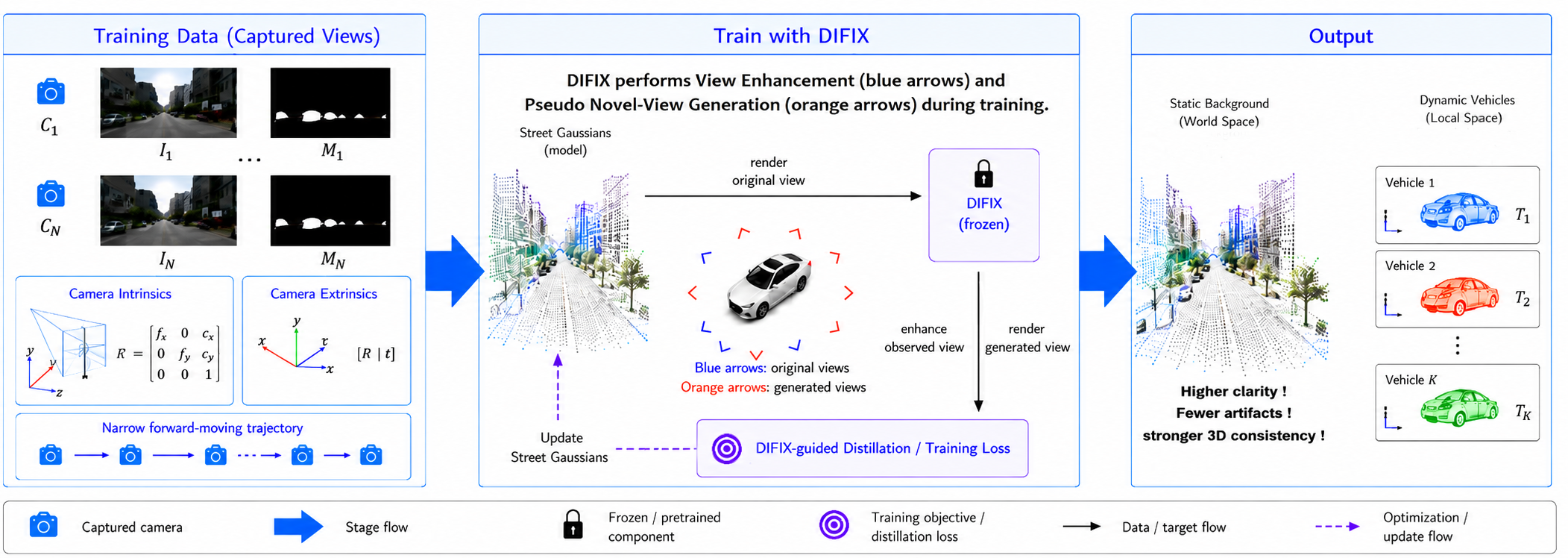}
    \caption{Overview of the proposed STGSD framework. During training, DIFIX is
    used for both observed-view enhancement and pseudo novel-view generation.
    The former refines renderings at captured viewpoints to provide higher-quality
    supervision, while the latter generates additional pseudo observations around
    the captured trajectory to improve under-observed regions. These complementary
    DIFIX-guided signals jointly optimize the Street Gaussian representation,
    leading to clearer scene reconstruction, fewer artifacts, and stronger 3D
    consistency. The optimized model directly renders novel views without
    additional DIFIX post-processing at inference time.}
    \label{fig:stgsd_pipeline}
\end{figure*}

\section{Related Work}
\label{sec:related_work}

\subsection{Dynamic Urban Scene Reconstruction}
\label{sec:related_dynamic}

The explicit representation and efficient rendering of 3D Gaussian Splatting
(3DGS)~\cite{kerbl2023gaussians} have motivated its extension to dynamic
environments. General dynamic Gaussian methods describe temporal changes using
deformation fields, time-dependent Gaussian attributes, or unified
spatiotemporal primitives~\cite{wu2024fourDGS,lin2024gaussianflow,chen2026pvg}. Although these
approaches support efficient dynamic rendering, urban driving scenes additionally
contain large-scale backgrounds, independently moving objects, long camera
trajectories, and frequent occlusions.

Driving-oriented methods commonly introduce scene structures tailored to these
characteristics. Street Gaussians~\cite{yan2024streetgaussians} decomposes the
scene into a static background and multiple foreground vehicles with optimizable
tracked poses. DrivingGaussian~\cite{zhou2024drivinggaussian} combines
incremental static Gaussians with composite dynamic Gaussian graphs, while
HUGS~\cite{zhou2024hugs} jointly models geometry, appearance, semantics, and
motion. OmniRe~\cite{chen2025omnire} extends object-level reconstruction to
more diverse dynamic foregrounds, and EVolSplat~\cite{miao2025evolsplat}
predicts urban Gaussians in a feed-forward manner.

Recent studies further reduce the dependence on object annotations or improve
motion representation. $S^3$Gaussian~\cite{huang2026s3gaussian} and
DeSiRe-GS~\cite{peng2025desiregs} explore self-supervised static--dynamic
decomposition, while SplatFlow~\cite{sun2025splatflow} and
EMD~\cite{wei2025emd} introduce continuous motion fields and motion-aware
embeddings. B\'ezierGS~\cite{ma2025beziergs} models object trajectories using
learnable B\'ezier curves, and Street Gaussians without 3D Object
Tracker~\cite{zhang2025streetnotracker} replaces conventional 3D tracking with
2D associations and implicit motion correction. SplatAD
~\cite{hess2025splatad} additionally supports joint camera and LiDAR rendering.

These methods mainly improve scene decomposition, motion modeling, and dynamic
object representation. In contrast, STGSD retains the compositional formulation
of Street Gaussians and uses DIFIX-guided observed-view enhancement for overall
quality improvement and pseudo novel-view supervision for under-constrained static regions.

\subsection{Sparse-View and Off-Trajectory Novel View Synthesis}
\label{sec:related_sparse}

Sparse-view 3DGS is prone to overfitting because Gaussian positions, scales, and
appearances receive insufficient constraints in unseen regions. Existing methods
alleviate this problem using depth priors, virtual-view supervision,
co-regularization, or explicit Gaussian constraints
~\cite{li2024dngaussian,zhang2024corgs,zhu2024fsgs,
xiong2023sparsegs}. DNGaussian~\cite{li2024dngaussian} regularizes Gaussian
geometry with normalized monocular depth, CoR-GS~\cite{zhang2024corgs}
exploits disagreement between independently optimized models, and
FSGS~\cite{zhu2024fsgs} combines depth guidance with virtual cameras.

Other approaches improve generalization by controlling rendering frequency,
model complexity, uncertainty, or initialization
~\cite{yu2024mipsplatting,xu2025dropoutgs,zheng2025nexusgs,
jang2025comapgs,zhao2025segs}. Mip-Splatting
~\cite{yu2024mipsplatting} reduces scale-dependent aliasing, while
DropoutGS~\cite{xu2025dropoutgs} suppresses overfitting by randomly dropping
Gaussian primitives. NexusGS~\cite{zheng2025nexusgs} introduces epipolar depth
priors, CoMapGS~\cite{jang2025comapgs} applies covisibility- and
uncertainty-aware supervision, and SE-GS~\cite{zhao2025segs} regularizes the
scene through uncertainty-aware self-ensembling.

Recent methods also address more challenging sparse inputs.
S2Gaussian~\cite{wan2025s2gaussian} combines sparse-view reconstruction with
super-resolution, while Free360~\cite{bao2025free360} targets unbounded
360-degree reconstruction from extremely sparse and unposed images. Although
these methods improve geometry and rendering stability, most rely primarily on
depth, model agreement, or parameter regularization and provide limited
image-level guidance for recovering unseen appearance. 

STGSD instead constructs
higher-quality pseudo observations at auxiliary viewpoints and distills their
appearance information into Street Gaussians.

\subsection{Diffusion Priors for 3D Reconstruction}
\label{sec:related_diffusion}

Diffusion models learn rich natural-image priors and have increasingly been used
to supplement missing observations in under-constrained 3D reconstruction.
3DGS-Enhancer~\cite{liu2024enhancer} uses a video diffusion prior to restore
view-consistent novel-view renderings, while Generative Sparse-View Gaussian
Splatting~\cite{kong2025generative} generates unseen observations with semantic
correspondence constraints. Scene-grounded video diffusion
~\cite{zhong2025taming} conditions generation on the current 3D representation
to improve extrapolated and occluded regions. GS-Diff
~\cite{mithun2025gsdiff} similarly generates multi-view pseudo observations for
large-scale scenes with sparse and uneven coverage.

Generative priors have also been introduced into urban reconstruction and
driving-scene synthesis. SGD~\cite{yu2025sgd} combines Gaussian Splatting with
diffusion supervision, StreetCrafter~\cite{yan2025streetcrafter} employs
LiDAR-conditioned video diffusion for controllable street-view generation, and
RGE-GS~\cite{du2025rgegs} uses reward-guided selection to reduce inconsistent
generated content. Diffusion restoration has further been applied to degraded
inputs such as motion-blurred observations~\cite{lee2025dietgs}. These methods
demonstrate the potential of generative supervision, but unconstrained outputs
may introduce hallucinated textures, inconsistent geometry, or unstable dynamic
object boundaries.

As a single-step diffusion model, DIFIX3D+~\cite{wu2025difix3dplus} avoids repeated multi-step denoising and can therefore correct artifacts in NeRF and 3DGS renderings more efficiently. More importantly, its encoder--decoder design is adapted to imperfect 3D representations, making its corrected pseudo observations more suitable for distillation back into 3DGS to improve rendering quality, multi-view consistency, and scene representation.

STGSD extends DIFIX-guided distillation to dynamic driving scenes and uses the generated novel-view observations only as training supervision. This enables the optimized Street Gaussian representation to directly render high-quality novel views without diffusion-based post-processing at inference time.

\section{Method}
\label{sec:method}

\subsection{Overview}
\label{sec:method_overview}

Given a sequence of calibrated images captured along a driving trajectory, we
denote the training data and camera trajectory as
\begin{equation}
    \mathcal{D}
    =
    \left\{
    \left(c_i,I_i,M_i,t_i\right)
    \right\}_{i=1}^{N},
    \qquad
    \mathcal{T}
    =
    \left\{
    \left(\mathbf{R}_i,\mathbf{p}_i,t_i\right)
    \right\}_{i=1}^{N},
    \label{eq:problem_definition}
\end{equation}
where $c_i$ denotes the camera parameters, $I_i\in\mathbb{R}^{H\times W\times3}$
is the captured RGB image, $M_i\in\{0,1\}^{H\times W}$ is the valid
supervision mask, and $t_i$ denotes the corresponding timestamp.
$\mathbf{R}_i$ and $\mathbf{p}_i$ denote the camera rotation and translation,
respectively, along the captured trajectory $\mathcal{T}$. Our goal is to optimize a Street Gaussian
representation $\mathcal{G}_{\theta}$ that reconstructs the dynamic scene
while maintaining high rendering quality beyond the observed trajectory.

The overall pipeline of STGSD is shown in
Fig.~\ref{fig:stgsd_pipeline}. Starting from the captured images and camera
trajectory, Street Gaussians provides the underlying compositional
representation of the static background and dynamic vehicles. During
training, DIFIX is introduced as an additional image-level prior to improve
the Gaussian representation, while the optimized model directly produces
novel-view renderings without diffusion-based post-processing at inference
time.

\begin{figure}[t]
    \centering
    \includegraphics[width=\linewidth]{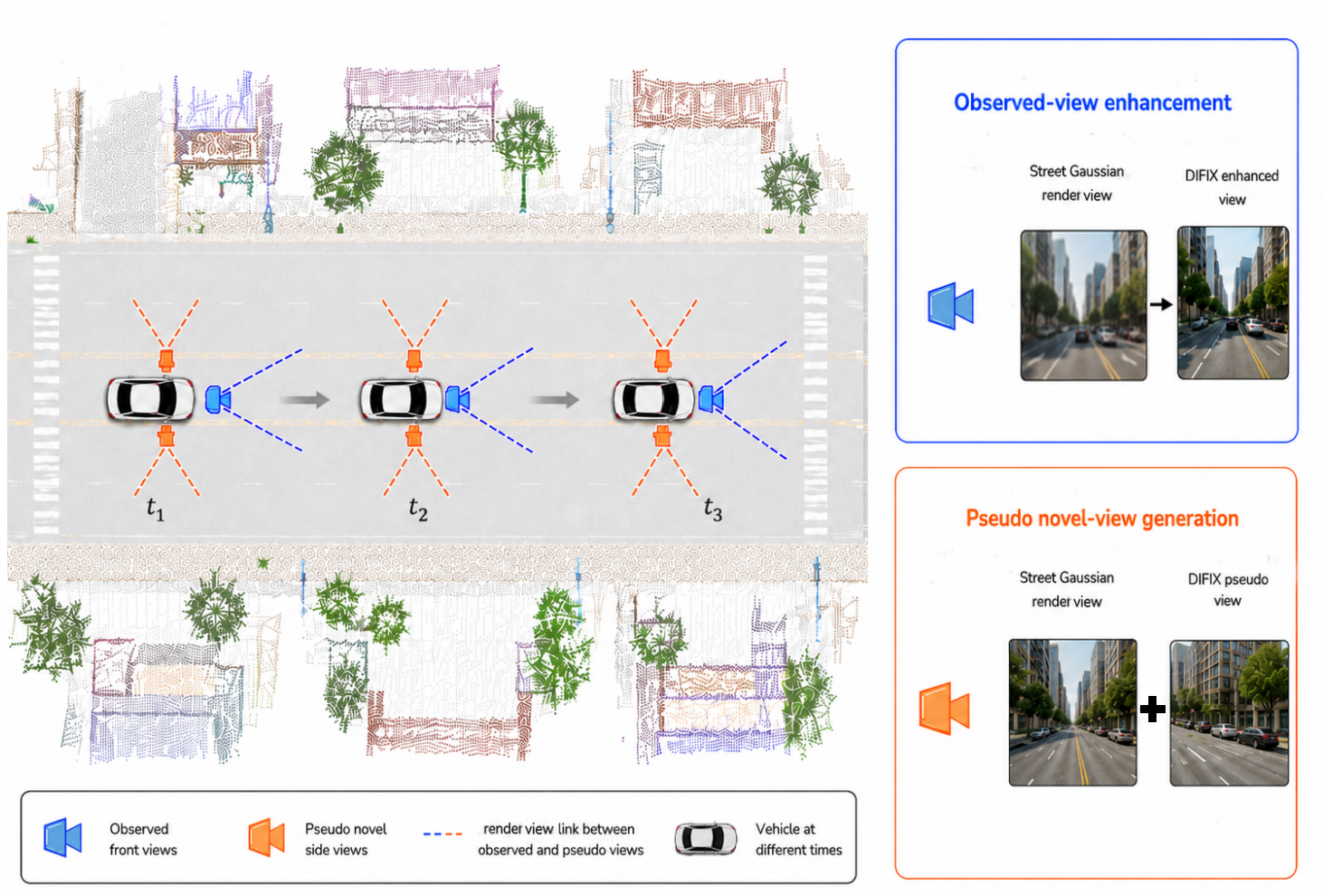}
    \caption{DIFIX-guided observed-view enhancement and pseudo novel-view
    generation. Blue cameras denote captured viewpoints, where DIFIX improves
    degraded Street Gaussian renderings. Orange cameras denote auxiliary
    viewpoints sampled between neighboring observations, where DIFIX provides
    pseudo observations for under-constrained regions. The two complementary
    signals improve reconstruction fidelity and novel-view consistency.}
    \label{fig:method_details}
\end{figure}

As detailed in Fig.~\ref{fig:method_details}, the DIFIX-guided training
contains two complementary components. \textbf{Observed-view enhancement}
improves supervision at captured viewpoints to reduce reconstruction
degradation in dynamic scenes, whereas \textbf{pseudo novel-view generation}
extends supervision beyond the narrow driving trajectory to constrain
under-observed regions. The following sections describe these two components
in detail.

\subsection{Street Gaussians and DIFIX Prior}
\label{sec:street_difix}

We adopt Street Gaussians~\cite{yan2024streetgaussians} as the underlying
dynamic-scene representation. A scene is decomposed into a static background
and $K$ independently moving objects:
\begin{equation}
    \mathcal{G}_{\theta}
    =
    \mathcal{G}^{\mathrm{bg}}
    \cup
    \left\{
        \mathcal{G}^{\mathrm{obj}}_k
    \right\}_{k=1}^{K}.
    \label{eq:scene_decomposition}
\end{equation}
The background Gaussians are represented in world coordinates, whereas each
dynamic object is represented in its local coordinate system. At time $t_i$,
the $k$-th object is transformed into world coordinates by its tracked pose
$\mathbf{T}_{k,i}$. Rendering at camera $c_i$ can therefore be written as
\begin{equation}
    \hat I_i
    =
    \mathcal{R}
    \left(
        \mathcal{G}^{\mathrm{bg}}
        \cup
        \bigcup_{k=1}^{K}
        \mathbf{T}_{k,i}\mathcal{G}^{\mathrm{obj}}_k,
        c_i
    \right),
    \label{eq:street_render}
\end{equation}
where $\mathcal{R}$ denotes differentiable Gaussian rasterization.

Although such decomposition effectively models independently moving objects,
the reconstructed geometry and appearance remain strongly dependent on the
captured observations. Motion, occlusion, imperfect tracking, and sparse
viewpoint coverage can therefore leave local blur, floating artifacts, and
incomplete structures in the optimized representation.

To introduce an image restoration prior, we employ the pretrained and frozen
DIFIX model~\cite{wu2025difix3dplus}. Given a detached Gaussian rendering
$\hat I$, the DIFIX encoder maps it into the latent space,
\begin{equation}
    \mathbf{z}_0
    =
    s\,
    \mathcal{E}
    \left(
        2\operatorname{sg}(\hat I)-1
    \right),
    \label{eq:difix_encode}
\end{equation}
where $\mathcal{E}$ denotes the VAE encoder, $s$ is the latent scaling factor,
and $\operatorname{sg}(\cdot)$ denotes stop-gradient.

At diffusion timestep $\tau$, Gaussian noise
$\boldsymbol{\epsilon}\sim\mathcal{N}(\mathbf{0},\mathbf{I})$ is injected:
\begin{equation}
    \mathbf{z}_{\tau}
    =
    \sqrt{\bar{\alpha}_{\tau}}\mathbf{z}_0
    +
    \sqrt{1-\bar{\alpha}_{\tau}}\boldsymbol{\epsilon}.
    \label{eq:difix_forward}
\end{equation}
The frozen denoising network predicts
\begin{equation}
    \hat{\boldsymbol{\epsilon}}_{\tau}
    =
    \epsilon_{\phi}
    \left(
        \mathbf{z}_{\tau},
        \tau,
        \mathbf{e}_{p}
    \right),
    \label{eq:difix_prediction}
\end{equation}
where $\mathbf{e}_{p}$ is the text-conditioning embedding and $\phi$ denotes
the fixed DIFIX parameters. A clean latent is recovered in a single denoising
step:
\begin{equation}
    \hat{\mathbf{z}}_0
    =
    \frac{
        \mathbf{z}_{\tau}
        -
        \sqrt{1-\bar{\alpha}_{\tau}}
        \hat{\boldsymbol{\epsilon}}_{\tau}
    }{
        \sqrt{\bar{\alpha}_{\tau}}
    }.
    \label{eq:difix_reverse}
\end{equation}
Finally, the decoder $\mathcal{D}$ reconstructs the enhanced image
\begin{equation}
    \tilde I
    =
    \Pi_{[0,1]}
    \left(
        \frac{
            \mathcal{D}
            \left(
                \hat{\mathbf{z}}_0/s
            \right)+1
        }{2}
    \right),
    \label{eq:difix_output}
\end{equation}
where $\Pi_{[0,1]}$ clips the output to the valid image range. Importantly,
$\tilde I$ is used as training guidance rather than as an inference-time
replacement for Gaussian rendering.

\subsection{Observed-View Enhancement}
\label{sec:observed_view_enhancement}

Dynamic-scene complexity can produce reconstruction errors even at captured
viewpoints. We therefore use DIFIX to correct the current Street Gaussian
rendering and introduce its restoration prior into observed-view optimization.

For an observed camera $c_i$, we first render
\begin{equation}
    \hat I_i
    =
    \mathcal{R}
    \left(
        \mathcal{G}_{\theta},c_i
    \right),
    \label{eq:observed_render}
\end{equation}
and obtain the DIFIX-enhanced result
\begin{equation}
    \tilde I_i
    =
    \mathcal{F}_{\mathrm{DIFIX}}
    \left(
        \operatorname{sg}(\hat I_i);\tau_i
    \right),
    \label{eq:observed_difix}
\end{equation}
where $\mathcal{F}_{\mathrm{DIFIX}}$ summarizes
Eqs.~\eqref{eq:difix_encode}--\eqref{eq:difix_output}.

The captured image remains the most reliable observation of the scene.
Therefore, rather than directly replacing it with the diffusion output, we
construct a conservative enhanced target:
\begin{equation}
    I_i^{\mathrm{enh}}
    =
    (1-\alpha_i)I_i
    +
    \alpha_i\tilde I_i,
    \qquad
    0\leq\alpha_i\leq1.
    \label{eq:observed_target}
\end{equation}
Here, $\alpha_i$ controls the strength of DIFIX guidance. In practice, the
enhancement strength is kept small and unreliable corrections are discarded,
so that DIFIX provides a restoration direction without overriding the
scene-specific appearance contained in the captured image.

The corresponding observed-view objective is
\begin{equation}
\begin{aligned}
    \mathcal{L}_{\mathrm{obs}}^{i}
    =
    &(1-\lambda_{\mathrm{ssim}})
    \mathcal{L}_{1}
    \left(
        \hat I_i,
        I_i^{\mathrm{enh}};
        M_i
    \right)
    \\
    &+
    \lambda_{\mathrm{ssim}}
    \left[
        1-
        \operatorname{SSIM}
        \left(
            \hat I_i,
            I_i^{\mathrm{enh}};
            M_i
        \right)
    \right].
    \label{eq:observed_loss}
\end{aligned}
\end{equation}
Since DIFIX is detached from the optimization graph, gradients are propagated
only through the Gaussian renderer. The corrected image prior is thus absorbed
into $\mathcal{G}_{\theta}$ rather than applied as post-processing.

\subsection{Pseudo Novel-View Generation}
\label{sec:pseudo_novel_view_generation}

Observed-view enhancement improves reconstruction quality at captured
viewpoints but cannot compensate for the limited viewpoint coverage of
vehicle-mounted cameras. We therefore sample auxiliary poses between
temporally adjacent observations and construct pseudo supervision beyond the
original trajectory.

For two neighboring cameras $c_a$ and $c_b$ from the same camera stream, we
sample an interpolation ratio
$\gamma\sim\mathcal{U}(\gamma_{\min},\gamma_{\max})$, while discarding camera
pairs whose baseline exceeds a predefined threshold. The virtual pose and
timestamp are obtained by
\begin{equation}
\begin{aligned}
    \mathbf{p}_v
    &=
    (1-\gamma)\mathbf{p}_a+\gamma\mathbf{p}_b,\\
    \mathbf{R}_v
    &=
    \operatorname{Proj}_{\mathrm{SO}(3)}
    \left[
        (1-\gamma)\mathbf{R}_a+\gamma\mathbf{R}_b
    \right],\\
    t_v
    &=
    (1-\gamma)t_a+\gamma t_b,
\end{aligned}
\label{eq:virtual_camera}
\end{equation}
where $\operatorname{Proj}_{\mathrm{SO}(3)}(\cdot)$ projects the interpolated
matrix onto a valid rotation. This construction keeps each auxiliary camera
consistent with the local spatial and temporal neighborhood of the captured
trajectory.

The current Street Gaussian representation is first rendered at the virtual
camera $c_v$, and the detached rendering is enhanced by DIFIX:
\begin{equation}
    \hat I_v
    =
    \mathcal{R}(\mathcal{G}_{\theta},c_v),
    \qquad
    \tilde I_v
    =
    \mathcal{F}_{\mathrm{DIFIX}}
    \left(
        \operatorname{sg}(\hat I_v);\tau_v
    \right).
    \label{eq:virtual_generation}
\end{equation}
Since no ground-truth image exists at $c_v$, we conservatively combine the
DIFIX result with the current rendering:
\begin{equation}
    I_v^{\mathrm{pseudo}}
    =
    (1-\beta_v)\operatorname{sg}(\hat I_v)
    +
    \beta_v\tilde I_v,
    \qquad
    0<\beta_v<1.
    \label{eq:virtual_target}
\end{equation}
Thus, DIFIX supplies a corrective appearance prior rather than freely
replacing the current scene estimate.

\paragraph{Reliable-region masking}
Because DIFIX does not explicitly model object motion, pseudo supervision is
restricted to reliable static regions. We first retain pixels with sufficient
accumulated opacity and then remove dynamic-object regions inherited from the
two neighboring observations:
\begin{equation}
    M_v^{\mathrm{valid}}
    =
    \mathbf{1}
    \left[A_v>\tau_{\mathrm{acc}}\right]
    \odot
    \left(1-(O_a\lor O_b)\right),
    \label{eq:virtual_valid_mask}
\end{equation}
where $A_v$ denotes accumulated opacity and $O_a,O_b$ denote dynamic-object
masks. Candidate virtual views with insufficient valid-region coverage are
discarded.

To further suppress unreliable diffusion corrections, we measure the masked
difference between the enhanced and original renderings,
\begin{equation}
    d_v
    =
    \mathcal{L}_{1}
    \left(
        \tilde I_v,\hat I_v;
        M_v^{\mathrm{valid}}
    \right),
    \qquad
    \tau_{\min}\leq d_v\leq\tau_{\max}.
    \label{eq:virtual_gate}
\end{equation}
Only moderately corrected views are retained, avoiding both ineffective
enhancement and excessive modifications that are more likely to introduce
hallucinated content.

The accepted pseudo observations provide additional image-space constraints
for under-observed regions and are incorporated into training using an L1--SSIM
objective analogous to Eq.~\eqref{eq:observed_loss}.

\subsection{Training Objective}
\label{sec:training_objective}

We retain the original Street Gaussian reconstruction objective,
\begin{equation}
\begin{aligned}
    \mathcal{L}_{\mathrm{SG}}
    =
    &\mathcal{L}_{\mathrm{rgb}}
    +
    \lambda_{\mathrm{sky}}
    \mathcal{L}_{\mathrm{sky}}
    +
    \lambda_{\mathrm{obj}}
    \mathcal{L}_{\mathrm{obj}}
    \\
    &+
    \lambda_{\mathrm{depth}}
    \mathcal{L}_{\mathrm{depth}}
    +
    \lambda_{\mathrm{cc}}
    \mathcal{L}_{\mathrm{cc}},
    \label{eq:street_loss}
\end{aligned}
\end{equation}
where the auxiliary terms follow Street Gaussians.

For a set of sampled observed views $\mathcal{C}_{\mathrm{obs}}$ and accepted
pseudo novel views $\mathcal{C}_{\mathrm{novel}}$, we aggregate the additional
DIFIX-guided supervision as
\begin{equation}
    \mathcal{L}_{\mathrm{O}}
    =
    \frac{1}
    {|\mathcal{C}_{\mathrm{obs}}|}
    \sum_{i\in\mathcal{C}_{\mathrm{obs}}}
    \mathcal{L}_{\mathrm{obs}}^{i},
    \label{eq:observed_total}
\end{equation}
and
\begin{equation}
    \mathcal{L}_{\mathrm{N}}
    =
    \frac{1}
    {|\mathcal{C}_{\mathrm{novel}}|}
    \sum_{v\in\mathcal{C}_{\mathrm{novel}}}
    \mathcal{L}_{\mathrm{novel}}^{v},
    \label{eq:novel_total}
\end{equation}
where $\mathcal{L}_{\mathrm{novel}}^{v}$ is defined analogously to
Eq.~\eqref{eq:observed_loss}, replacing
$(\hat I_i,I_i^{\mathrm{enh}},M_i)$ with
$(\hat I_v,I_v^{\mathrm{pseudo}},M_v^{\mathrm{valid}})$.

The DIFIX-guided update can therefore be summarized as
\begin{equation}
    \mathcal{L}
    =
    \mathcal{L}_{\mathrm{SG}}
    +
    \lambda_{\mathrm{O}}
    \mathcal{L}_{\mathrm{O}}
    +
    \lambda_{\mathrm{N}}
    \mathcal{L}_{\mathrm{N}}.
    \label{eq:overall_loss}
\end{equation}
The detailed update schedule, target acceptance thresholds, loss weights, and
validation-based safeguard are described in
Sec.~\ref{sec:experimental_setup}. These mechanisms control how the generated
supervision is introduced during training, while the two principal components
of STGSD remain observed-view enhancement and pseudo novel-view generation.

\section{Experiments}
\label{sec:experiments}

\subsection{Experimental Setup}
\label{sec:experimental_setup}

\textbf{Datasets.}
We evaluate STGSD on two widely used autonomous-driving benchmarks, the
Waymo Open Dataset~\cite{sun2020scalability} and the KITTI~\cite{geiger2012we}. For Waymo, we select six sequences containing
dynamic traffic participants, complex ego-vehicle motion, and varying
illumination conditions. Following Street Gaussians, we use 3D bounding boxes
generated by the detector~\cite{wu2022casa} and
tracker~\cite{wu2021tracking}. For KITTI, we use the officially provided
object tracklets. Sequences shorter than 200 frames are used in full, while
longer sequences are limited to 200 frames. For both datasets, scenes are
initialized from filtered COLMAP point clouds, with foreground masks, sky
masks, and LiDAR depth supervision adopted from the Street Gaussian setting
when available.

\begin{figure*}[t]
    \centering
    \includegraphics[width=\textwidth]{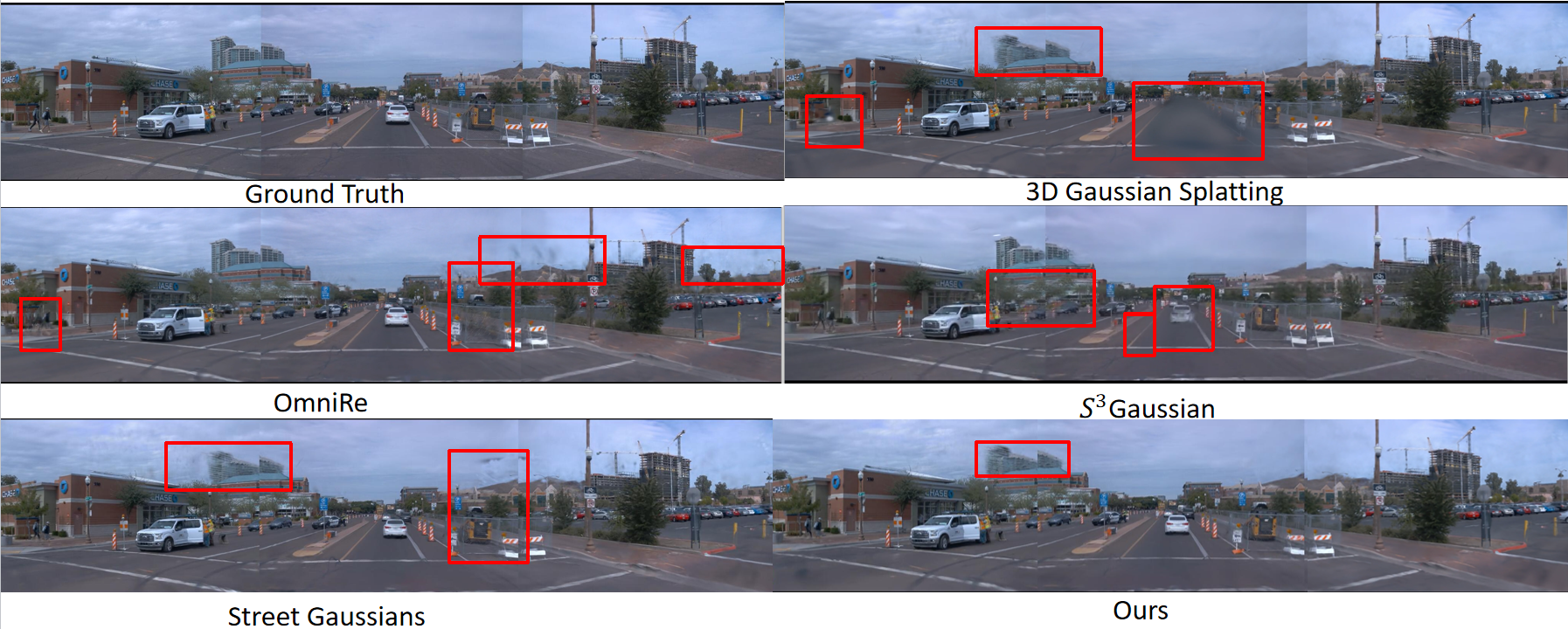}
    \caption{Qualitative comparison results on the Waymo Open
    Dataset~\cite{sun2020scalability}. Red boxes highlight severe artifacts and blur. STGSD produces cleaner renderings and more complete
    background structures than existing methods.}
    \label{fig:qual_waymo}
\end{figure*}

\textbf{Baselines and metrics.}
We compare STGSD with representative Gaussian-based reconstruction methods,
including 3DGS~\cite{kerbl2023gaussians}, Street Gaussians
(STGS)~\cite{yan2024streetgaussians}, OmniRe~\cite{chen2025omnire}, and
$\mathrm{S}^{3}$Gaussian~\cite{huang2026s3gaussian}. Rendering quality is
evaluated using PSNR, SSIM, and LPIPS. Higher PSNR and SSIM indicate better
reconstruction fidelity, while lower LPIPS indicates better perceptual
quality.

\textbf{Implementation details.}
STGSD is trained for 10,000 base iterations using the original Street Gaussian
representation for the static background, dynamic objects, and sky. The base
photometric objective combines L1 and SSIM losses with
$\lambda_{\mathrm{ssim}}=0.2$. The weights of sky supervision, object
regularization, and LiDAR depth supervision are set to $0.05$, $0.1$, and
$0.1$, respectively. Gaussian densification starts at
iteration 500 and is performed every 100 iterations, while opacity is reset
every 3,000 iterations. Because the ten distillation rounds add 500 optimization
steps in total, all competing methods are trained for 10,500 steps for a fair
comparison, with their remaining settings unchanged.

\textbf{DIFIX-guided distillation.}
The DIFIX-guided supervision is introduced from iteration 999 and activated
every 1,000 iterations. Each distillation round samples 8 observed views and
5 interpolated pseudo novel views, followed by 50 additional optimization
steps. For observed views, a DIFIX correction is retained only if the corrected
result does not reduce PSNR with respect to the captured image compared with the
original rendering.

Pseudo novel cameras are generated between temporally adjacent views using an
interpolation ratio sampled from $[0.35,0.65]$, with the camera baseline
limited to 4.0 meters. A pseudo novel view is retained only when its accumulated
opacity mask has at least 0.85 valid coverage and the mean DIFIX correction
magnitude lies in $[0.001,0.06]$. We set $\lambda_{\mathrm{O}}=0.10$ and
$\lambda_{\mathrm{N}}=0.045$, where the latter corresponds to an additional
pseudo novel-view factor of 0.45. During pseudo novel-view optimization, real-view supervision is
retained as an anchor to preserve the fidelity of captured viewpoints.

To avoid degradation caused by unreliable pseudo supervision, each
distillation round is evaluated on a fixed set of training views. The update
is accepted only when PSNR on this fixed evaluation set does not decrease;
otherwise, the Gaussian parameters are restored to their pre-distillation state.

\subsection{Quantitative Results}
\label{sec:quantitative_results}

\begin{table}[t]
    \centering
    \caption{Quantitative results on the Waymo Open Dataset.}
    \label{tab:waymo_results}
    \setlength{\tabcolsep}{8pt}
    \begin{tabular}{lccc}
        \toprule
        Method & PSNR$\uparrow$ & SSIM$\uparrow$ & LPIPS$\downarrow$ \\
        \midrule
        3DGS (SIGGRAPH 2023) & 24.137 & 0.778 & 0.3149 \\
        STGS (ECCV 2024) & 25.379 & 0.803 & 0.2795 \\
        OmniRe (ICLR 2025) & 25.566 & 0.798 & 0.3176 \\
        $\mathrm{S}^{3}$Gaussian (ICRA 2026) & 25.597 & 0.807 & 0.3047 \\
        Ours & \textbf{25.803} & \textbf{0.810} & \textbf{0.2713} \\
        \bottomrule
    \end{tabular}
\end{table}

\begin{table}[t]
    \centering
    \caption{Quantitative results on KITTI.}
    \label{tab:kitti_results}
    \setlength{\tabcolsep}{8pt}
    \begin{tabular}{lccc}
        \toprule
        Method & PSNR$\uparrow$ & SSIM$\uparrow$ & LPIPS$\downarrow$ \\
        \midrule
        3DGS (SIGGRAPH 2023) & 20.864 & 0.680 & 0.2641 \\
        STGS (ECCV 2024) & 21.454 & 0.689 & 0.2525 \\
        OmniRe (ICLR 2025) & 21.567 & \textbf{0.706} & 0.3032 \\
        $\mathrm{S}^{3}$Gaussian (ICRA 2026) & 21.392 & 0.687 & 0.2643 \\
        Ours & \textbf{21.607} & 0.702 & \textbf{0.2470} \\
        \bottomrule
    \end{tabular}
\end{table}

Tables~\ref{tab:waymo_results} and~\ref{tab:kitti_results} report the
quantitative results. On Waymo, STGSD achieves the best performance across
all three metrics, demonstrating improvements in both reconstruction fidelity
and perceptual quality. On KITTI, STGSD obtains the best PSNR and LPIPS while
maintaining SSIM close to the best-performing method. The consistent gains
across the two datasets indicate that the proposed DIFIX-guided supervision
generalizes across different driving-scene capture settings.

Figure~\ref{fig:qual_waymo} compares the rendering quality of different
Gaussian-based methods on Waymo. Existing approaches can reconstruct the
overall street layout but often exhibit blurred textures, floating artifacts,
and incomplete structures in weakly observed regions. In contrast, STGSD
produces cleaner backgrounds and sharper structural details. Importantly, all
STGSD results are rendered directly from the optimized Gaussian
representation without DIFIX-based post-processing at inference time.
While STGSD substantially reduces the blur in most blurry regions, a
small amount of residual degradation remains in severely under-observed areas,
as discussed in Sec.~\ref{sec:limitations}.

\begin{table}[t]
    \centering
    \caption{Ablation study on the Waymo Open Dataset. The three rows
    correspond to STGS, STGS with observed-view enhancement, and the full
    STGSD, respectively.}
    \label{tab:ablation}
    \setlength{\tabcolsep}{4pt}
    \begin{tabular}{ccccc}
        \toprule
        \shortstack{Observed-View\\Enhancement} &
        \shortstack{Pseudo Novel-View\\Generation} &
        PSNR$\uparrow$ & SSIM$\uparrow$ & LPIPS$\downarrow$ \\
        \midrule
        -- & --
        & 25.379 & 0.803 & 0.2795 \\
        $\checkmark$ & --
        & 25.684 & 0.809 & 0.2747 \\
        $\checkmark$ & $\checkmark$
        & \textbf{25.803} & \textbf{0.810} & \textbf{0.2713} \\
        \bottomrule
    \end{tabular}
\end{table}

\subsection{Ablation Study}
\label{sec:ablation}

We progressively introduce the two proposed components into Street
Gaussians. As shown in Table~\ref{tab:ablation}, the first row represents the
original STGS baseline, the second row adds observed-view enhancement, and the
third row further incorporates pseudo novel-view generation to form the full
STGSD framework. The full model consistently improves all three metrics over
the baseline, demonstrating the complementary benefits of the two components.

Observed-view enhancement alone already improves the reconstruction quality over the STGS baseline. Further incorporating pseudo novel-view generation yields additional gains, demonstrating the effectiveness of providing auxiliary supervision for under-constrained viewpoints.

\subsection{Limitations}
\label{sec:limitations}

Although STGSD improves reconstruction quality in most regions, its
performance is still limited in severely under-observed areas. In particular,
pseudo novel-view supervision is constructed from the current Gaussian
rendering and therefore cannot fully recover details when the underlying
geometry or appearance is already highly ambiguous. This issue is more
pronounced for distant regions and objects with very low image resolution,
where DIFIX can provide only limited restoration guidance.

An example is highlighted by the red box in the STGSD result in
Fig.~\ref{fig:qual_waymo}. Although the corresponding region is noticeably cleaner and less blurred than that of the baseline, some residual blur remains because distant scene content is observed from limited viewpoints and occupies only a small region in the input images, while the corresponding region is also weakly reconstructed in the original Street Gaussian representation. Improving supervision for such distant and severely under-constrained regions remains an important direction for future work.

\section{Conclusion}
\label{sec:conclusion}

We presented STGSD, a DIFIX-guided Street Gaussian framework for high-quality novel view synthesis in dynamic driving scenes. STGSD addresses two major limitations of existing dynamic Gaussian reconstruction. Observed-view enhancement introduces an image restoration prior at captured viewpoints to reduce persistent reconstruction artifacts, while pseudo novel-view generation provides additional supervision at under-constrained viewpoints to improve reconstruction quality. To improve the reliability of DIFIX-generated novel-view guidance in dynamic scenes, unstable object regions and excessively corrected novel views are filtered during training.

Experiments on the Waymo Open Dataset and KITTI demonstrate that STGSD
consistently improves rendering quality over representative Gaussian-based
baselines. Since DIFIX is used only to provide training-time supervision, the
optimized Street Gaussian representation directly renders novel views without
additional diffusion-based post-processing at inference time.

%
%
\bibliographystyle{IEEEtran}
\bibliography{main}
\end{document}